\documentclass[letterpaper, 10 pt, conference]{ieeeconf}  

\usepackage{graphicx}
\makeatletter
\let\MYcaption\@makecaption
\makeatother
\usepackage[font=footnotesize]{subcaption}
\makeatletter
\let\@makecaption\MYcaption
\makeatother
\usepackage{float}        
\usepackage{balance}   
\usepackage{flushend}
\usepackage{xcolor}

\usepackage{cite}
\usepackage{amsmath,amssymb,amsfonts}
\usepackage{algorithm}
\usepackage{algpseudocode}
\usepackage{bbm}
\algnewcommand\algorithmicinput{\textbf{Input:}}
\algnewcommand\algorithmicoutput{\textbf{Output:}}
\algnewcommand\Input{\item[\algorithmicinput]}
\algnewcommand\Output{\item[\algorithmicoutput]}
\usepackage{textcomp}
\usepackage{hyperref}
\usepackage{epsfig} 
\usepackage{multirow}
\usepackage{amsthm}
\theoremstyle{definition}
\newtheorem{theorem}{Theorem}

\newtheorem{definition}[theorem]{Definition}

\IEEEoverridecommandlockouts                              

\newcommand{\traj}{\mathbf{x}}
\newcommand{\ctrlu}{\mathbf{u}}
\newcommand{\ctrlv}{\mathbf{v}}
\newcommand{\ctrlvpred}{\ctrlv_{\text{pred}}}
\newcommand{\strategypred}{\xi^{\text{pred}}_{v}}
\newcommand{\wcbrt}{\mathrm{WCBRT}}
\newcommand{\worstbrt}{\mathrm{WCBRT}_{\infty}}
\newcommand{\predbrt}{\mathrm{PredBRT}}
\newcommand{\predbrat}{\mathrm{PredBRAT}}
\newcommand{\avoidbrt}{\wcbrt}
\newcommand{\valueavoid}{V_\text{A}}
\newcommand{\valueprediction}{V_\text{PA}}
\newcommand{\valueworst}{V_\text{W}}
\newcommand{\valuera}{V_\text{RA}}

\title{\LARGE \bf
Prediction-Conditioned Reach-Avoid Control Barrier Value Functions
}

\author{Hyeontae Sung$^{1}$, Zeyuan Feng$^{2}$, Somil Bansal$^{2}$, and Jason J. Choi$^{3}$
\thanks{$^{1}$Hyeontae Sung is with the Department of Electrical and Computer Engineering at the University of Maryland, College Park.
        {\tt\small}}%
\thanks{$^{2}$Zeyuan Feng and Somil Bansal is with the Department of Aeronautics and Astronautics at Stanford University.}%
\thanks{$^{3}$Jason Choi is with the Department of Electrical and Computer Engineering at the University of California, Los Angeles.}%
}

\begin{document}

\maketitle
\thispagestyle{empty}
\pagestyle{empty}

\begin{abstract}

Navigating dense, human-populated environments requires autonomous robots to be both safe and non-conservative.
Prediction-based planners, such as chance-constrained MPC, enable efficient motion over a finite horizon but can steer into states where future collisions become inevitable beyond the prediction horizon.
Meanwhile, Hamilton-Jacobi reachability guarantees infinite-horizon safety under worst-case assumptions, commonly resulting in overly cautious behavior.
We resolve this dilemma with a prediction-conditioned reach-avoid framework, in which the robot avoids collisions under predicted agent trajectories while steering out of the worst-case unsafe set within the prediction window.
The resulting value function acts as a barrier function in a minimal-intervention safety filter, guaranteeing infinite-horizon safety against the predicted behavior.
To handle multiple stochastic agents in real time, we introduce a GPU-parallelized, particle-based chance-constrained extension of the filter, which leverages a learned reach-avoid value function conditioned on forecasted action sequences.
Evaluated in multi-pedestrian crowd navigation scenarios with up to 10 agents, our method achieves substantially fewer collisions than standard reachability and chance-constrained MPC baselines, while remaining comparable in efficiency with the most performant baseline.

\end{abstract}

\section{Introduction}
\label{sec:intro}
\begin{figure*}[!ht] 
    \centering
    \captionsetup[subfloat]{labelformat=empty}{{\includegraphics[width=1.0\textwidth]{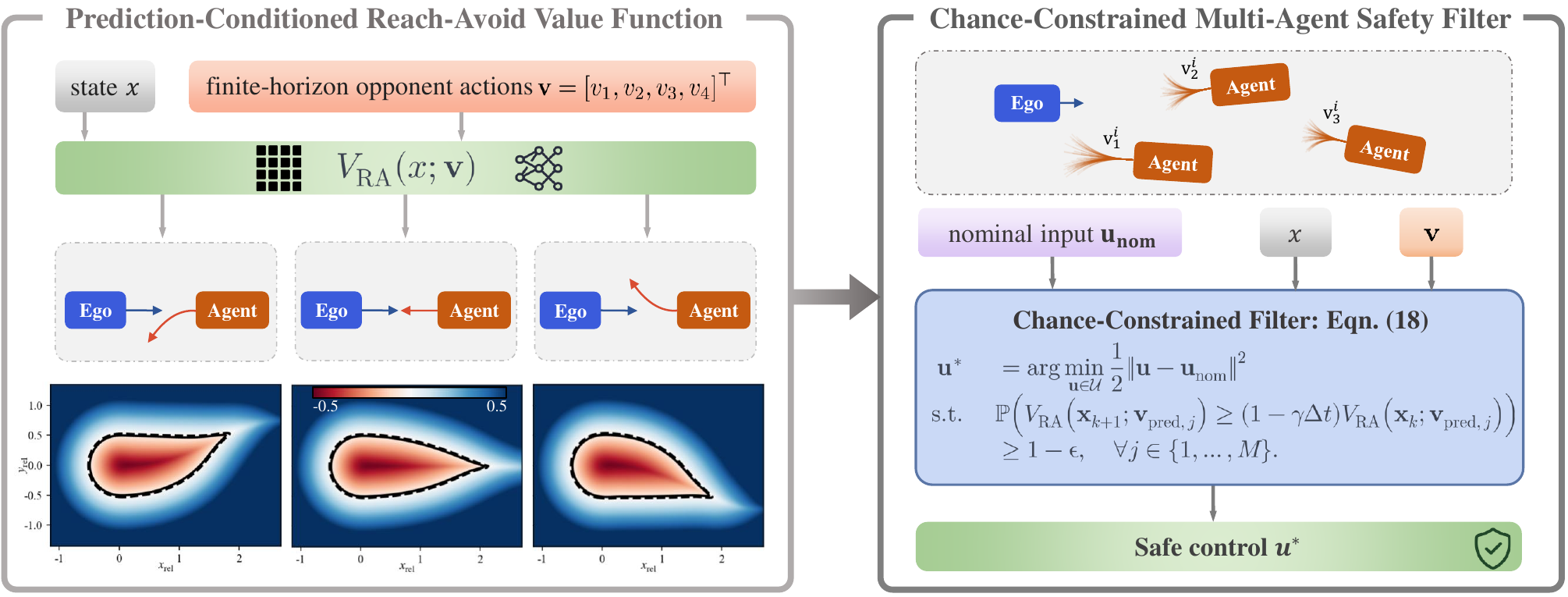} }}
    \vspace{-1.5em}
    \caption{Overview of Prediction-Conditioned Reach-Avoid Value Function and Chance-constrained Multi-Agent Safety Filter. (Left) $V_{RA}$ evaluates safety based on finite-horizon opponent predictions, with its target set being the worst-case safe set. In the bottom plots, the dashed contours enclose the unsafe set. (Right) Learned $V_{RA}$ acts as a barrier function in the chance-constrained filter, modifying a nominal input $u_{nom}$ into a safe control $u^*$.
    }
    \label{fig:overview}
    \vspace{-1.5em}
\end{figure*}

Deploying autonomous mobile robots into shared, unstructured environments, such as crowded plazas, requires them to navigate alongside external agents whose future actions cannot be predicted with certainty.
In these multi-agent settings, the robot must pursue its navigation goals while reasoning about the potential intents of neighboring agents to prevent steering into an unavoidable collision.
Hence, reconciling safety guarantees with efficient, proactive navigation remains a fundamental open challenge. 

To resolve this challenge, existing planning paradigms typically adopt one of two extremes, exposing a critical dilemma between finite-horizon efficiency and infinite-horizon safety. 
On one hand, many methods rely on trajectory predictions to maintain efficient progress. 
These approaches leverage upstream perception and intention-forecasting modules \cite{salzmann2020trajectron++, yuan2021agentformer, lee2026koopcast} to approximate the future trajectory distribution of surrounding agents. The predictions are then fed into downstream planners, such as chance-constrained Model Predictive Control (CC-MPC) \cite{ren2024recursively, sung2026prfmpc, nair2024predictive} to optimize an action sequence over a finite planning horizon.
While these predictive approaches achieve effective, socially compliant navigation in relatively uncluttered environments, they either lack formal viability guarantees by operating over a truncated horizon or rely on stringent assumptions, such as predictions that evolve consistently across planning steps and the existence of a control-invariant terminal set. 

On the other hand, guaranteeing hard, infinite-horizon safety in highly dynamic, multi-agent environments typically requires formulating a differential game where neighboring agents are treated as worst-case adversaries for all time.
Frameworks rooted in Hamilton-Jacobi (HJ) reachability \cite{bansal2017hamilton, bajcsy2019efficient, fisac2015reach}, robust MPC \cite{langson2004robust,rakovic2012parameterized}, and robust Control Barrier Functions (CBFs) \cite{choi2021robust, bahati2025control} enforce these guarantees by computing invariant sets against all dynamically admissible maneuvers of other agents. 
However, applying these methods in multi-agent settings introduces two main drawbacks. 
First, they typically ignore task objectives, and their worst-case assumptions lead to overly conservative unsafe sets, often resulting in the so-called ``frozen robot'' problem, where no progress can be made. 
Second, obtaining these infinite-horizon guarantees is often computationally prohibitive in multi-agent settings.
Classical grid-based HJ reachability solvers suffer from the curse of dimensionality \cite{mitchell2002application}, and even learning-based reachability tools struggle to adapt online to an arbitrarily large, time-varying number of neighboring agents \cite{teoh2026madr}.
Other robust methods face similar problems: robust MPC typically relies on linearized dynamics, while valid CBFs are difficult to synthesize for complex multi-agent systems.
Other modern learning-based multi-agent extensions, such as graph CBFs \cite{zhang2025gcbf+}, assume control authority over all agents, which is not applicable under our problem setting. 
We therefore observe this substantial gap in the safe navigation literature: predictive frameworks are efficient but myopic, while invariant set-based frameworks are safe but paralyzed by conservatism and computational complexity.

In this paper, we tackle this dilemma by establishing a filtering framework that formally bridges finite-horizon trajectory forecast with infinite-horizon control invariance. 
Rather than treating a surrounding agent as a worst-case adversary indefinitely, our formulation conditions safety on a predicted trajectory over a finite horizon and reverts to worst-case adversarial actions only beyond it.
This yields a \emph{prediction-conditioned} Backward Reach-Avoid Tube (BRAT) whose associated value function is proven to provide infinite-horizon safety against the predicted behavior. 
This value function is then utilized as the barrier function by a CBF safety filter to minimally steer a nominal performance-driven input into a provably safe control.
We subsequently leverage learning-based HJ reachability frameworks to extend this deterministic two-player formulation into a computationally tractable, sampling-based chance-constrained filter that accommodates multi-modal predictive distributions across multiple concurrent neighboring agents. 
Simulation results demonstrate that the proposed method sustains the lowest collision rates among the compared methods, without substantially sacrificing navigation performance in cluttered multi-agent environments.

\section{Background \& Problem Formulation}
\label{sec:background}
\subsection{Two-Player Differential Game Formulation}
Consider a constrained, continuous-time two-player differential game evolving over a horizon \( s \in [0, t] \):
\begin{equation} \label{eq:system}
    \dot{\mathbf{x}}(s) = f\!\big(\mathbf x(s), \mathbf u(s), \mathbf v(s)\big),
\end{equation}
where \( \dot{\mathbf{x}}(s) \in \mathbb{R}^n \), \( \mathbf{x}(s) \in \mathbb{R}^n \), \( \ctrlu(s) \in \mathbb{R}^m \), and \( \ctrlv(s) \in \mathbb{R}^p \) denote the system state derivative, the state, and the control inputs for Players 1 and 2 at time \(s\), respectively, with the initial state \(\mathbf{x}(0) = x \). We assume that the function \( f  \) is Lipschitz continuous in \( \mathbf x(s) \). 
The players' inputs are constrained to compact sets, $\mathbf{u}(s) \!\in\! U$ and $\mathbf{v}(s) \!\in\! V$.

We consider Player 1 the controlled ego agent, and Player 2 an uncontrolled opponent against whom we aim to ensure safety. 
Thus, Player 2 may act adversarially: while the ego agent pursues a specified objective (e.g., reaching a goal), Player 2 can realize a worst-case scenario (e.g., causing a collision). More formally, it is assumed that Player 2's action signal $v$ is unknown and chosen in reaction to the control $u$ via a nonanticipative strategy $\xi_v \in \Xi_{[0,t]}:\mathcal U_{[0,t]}\!\to\!\mathcal V_{[0,t]}$. 
Here, $\mathcal U$ and $\mathcal V$ are the sets of Lebesgue-measurable control signals taking values in $U$ and $V$ respectively, and the subscript $[0,t]$ indicates the time domain. 

\subsection{Problem Statements}
The fundamental challenge is bridging finite-horizon predictions and infinite-horizon safety guarantees. We first formulate a deterministic safety filtering problem. 
Let $\mathbf{u}_\text{nom}(s)$ be a performance-driven nominal control. Given a deterministic finite-horizon prediction of Player 2's action, $\ctrlvpred(s)$ for $s \in [0, T]$, we aim to design a real-time safety filter that computes a minimally modified safe control input $\mathbf{u}^*(s) \in \mathcal{U}$. 
Specifically, this filtered control must ensure safety against the predicted trajectory $\ctrlvpred(s)$ over the finite interval $[0, T]$, while simultaneously guaranteeing infinite-horizon safety against all admissible actions of Player 2 for the remaining time horizon $s > T$.

While establishing this deterministic guarantee against a single agent is the core guarantee we want to establish in this work, realistic autonomous navigation introduces two distinct complexities. 
First, the predicted future actions of the opponent agent could be uncertain rather than perfectly deterministic. 
Second, the environment could be populated by multiple dynamic agents, requiring the safety filter to simultaneously account for multiple adversaries. 
Because deriving strict deterministic safety guarantees under such high-dimensional stochasticity is generally intractable, we will extend the deterministic foundation into a practical, chance-constrained safety filter. 
This extended formulation accommodates probabilistic predicted trajectory distributions and enhances safety under multi-agent environments.

\subsection{Definition of Safety and Background on HJ Reachability}
In the Hamilton-Jacobi framework, safety is characterized by a user-defined failure set $\mathcal{X}_{\mathcal{F}} \subset \mathbb{R}^{n}$, which encodes unsafe states that must be avoided (e.g., collided states).
The safe set is formally captured by the definition of Backward Reachable Tube (BRT). 

\begin{definition}[Worst-case BRT \cite{herbert2020safe}] \label{def: avoid BRT}
The worst-case (avoid) BRT is the set of states from which Player 1 can control the system to avoid entering the failure set \( \mathcal{X}_{\mathcal{F}}\) over \( s \in [0,t] \), for all admissible Player 2's action strategies:
\color{black} \begin{equation}\label{eq: Avoid BRT}
\wcbrt(t, \mathcal{X}_{\mathcal{F}}) \!=\!\bigg\{ 
 x \;\bigg|\begin{array}{l} \exists \ctrlu \in \mathcal{U}_{[0,t]} \,  \text{s.t.}\; 
\forall \xi_v \in \Xi_{[0,t]},\\ \mathbf x(s) \notin \mathcal{X}_{\mathcal{F}},  \forall s \in [0,t] 
\end{array}\!\!\!\bigg\}.
\end{equation}
\end{definition}
This worst-case BRT represents a worst-case safe set over a time horizon $t$. When extended to the infinite time horizon $(t\rightarrow \infty)$, this set becomes the maximal robust control invariant set within $\mathcal{X}_{\mathcal{F}}^\complement$, which we denote as 
\begin{equation}
\worstbrt(\mathcal{X}_{\mathcal{F}}) := \lim_{t\rightarrow\infty} \wcbrt(t, \mathcal{X}_{\mathcal{F}}).    
\label{eq:worstbrt}
\end{equation}
However, this worst-case BRT can be overly conservative, as it does not leverage any prior information about Player 2. To reduce this conservatism with a period of known predicted Player 2's actions, we introduce the following.

\begin{definition}[Prediction-conditioned BRT] \label{def: pred BRT}
The prediction-conditioned avoid BRT is the set of states from which Player 1 can control the system to avoid entering the failure set \( \mathcal{X}_{\mathcal{F}}\) over \( s \in [0,t] \), conditioned on a specific predicted opponent action sequence \( \ctrlvpred(\cdot) \):
\begin{equation}\label{eq: PredAvoid BRT}
\begin{aligned}
\predbrt(t, \mathcal{X}_{\mathcal{F}}; \ctrlvpred) \!= \!\bigg\{ 
 x \;\bigg|\!\begin{array}{l} \text{under}\; \ctrlv \!=\! \ctrlvpred, \exists \ctrlu \in \mathcal{U}_{[0,t]} \,   \\ \text{s.t.}\; \mathbf x(s) \notin \mathcal{X}_{\mathcal{F}},  \forall s \in [0,t] 
\end{array}\!\!\!\bigg\}.
\end{aligned}
\end{equation}
\end{definition}

HJ reachability characterizes the safe sets through the value functions derived from the dynamic programming principle. 
To define the value functions, we consider a Lipschitz continuous function $g$ which characterizes the failure set as its zero-sublevel set: $\mathcal{X}_{\mathcal F}=\{x \mid g(x)\le 0\}$.
Then, the value functions for the worst-case under non-anticipated strategy of Player 2 and the prediction-conditioned avoid BRTs under predicted Player 2's actions can be defined as follows:
\begin{align}
    \color{black}\valueavoid(x,t) &:=  \min_{\xi_v \in \Xi_{[0,t]}} \max_{\ctrlu \in \mathcal{U}_{[0,t]}} \min_{s \in [0,t]} g\big(\mathbf x(s)\big),\label{eq:avoid_value}
    \\
    \color{black}\valueprediction(x,t;\textbf{v}_{\text{pred}}) &:=  \max_{\ctrlu \in \mathcal{U}_{[0,t]}} \min_{s \in [0,t]} g\big(\mathbf x(s)\big),\label{eq:predavoid_value}
\end{align}
where $\traj$ in \eqref{eq:avoid_value} is under Player 2's strategy $\xi_v$, and $\traj$ in \eqref{eq:predavoid_value} is under $\ctrlv = \ctrlvpred$. Under these definitions, the worst-case and prediction-conditioned avoid BRTs become the zero-superlevel sets of the value functions:
\begin{equation} \label{eq:avoid_set}
\avoidbrt(t,\mathcal{X}_{\mathcal F}) = \{\, x \mid \valueavoid(x,t) \ge 0 \,\},
\end{equation}
\begin{equation} \label{eq:predavoid_set}
\predbrt(t,\mathcal{X}_{\mathcal F};\textbf{v}_{\text{pred}}) = \{\, x \mid \valueprediction(x,t;\ctrlvpred) \ge 0 \,\}.
\end{equation}
With $t\rightarrow \infty$, we can define $\valueworst := \lim_{t\rightarrow\infty} \valueavoid(x, t)$, which is the infinite-horizon worst-case BRT value function, and $\worstbrt = \{\, x \mid \valueworst(x) \ge 0 \,\}$.
The value functions in \eqref{eq:avoid_value}–\eqref{eq:predavoid_value} can be solved numerically by the level set methods~\cite{mitchell2007toolbox, Bui2026OptimizedDP} or can be approximated by a physics-informed neural network \cite{bansal2020deepreach}, which we detail further in \ref{sec:deepreach}.

\textbf{\textit{Running Example:}}
We model the ego robot (Player 1) and the human opponent (Player 2) as an extended unicycle and a constant-speed unicycle model respectively, which are then transformed into relative dynamics expressed in the robot body frame. The relative state is defined as $\mathbf{x}_{\text{rel}} = [x_{\text{rel}}, y_{\text{rel}}, \theta_{\text{rel}}, v]^\top$, where $(x_{\text{rel}}, y_{\text{rel}}, \theta_{\text{rel}})$ represents the human opponent's pose in the ego robot's body frame, and $v$ is the ego robot's linear speed. The continuous-time relative dynamics are given by $\dot{\mathbf{x}}_{\text{rel}} = [-v + v_h \cos\theta_{\text{rel}} + \omega y_{\text{rel}},\ v_h \sin\theta_{\text{rel}} - \omega x_{\text{rel}},\ \omega_h - \omega,\ a]^\top$, where the robot's control input is $\mathbf{u} := [\omega, a]^\top$, subject to the angular velocity bound $\omega \in [-1, 1]$ rad/s, the acceleration bound $a \in [-2, 2]$ m/s$^2$, and speed bound $v \in [0.1, 1.0]$ m/s. The human action is defined by the angular velocity $\omega_h \in [-2, 2]$ rad/s with a constant speed of $v_h = 1$ m/s. The human moves at least as fast as the robot, and its larger angular-velocity bound further gives them an advantage. The failure set is defined by a minimum safety radius $r$: $\mathcal{X}_{\mathcal{F}}\!=\!\{ \mathbf{x}_{\text{rel}} \mid \| (x_{\text{rel}}, y_{\text{rel}}) \| \le r \}$.

To illustrate the worst-case avoid BRT and the prediction-conditioned BRT,
consider a single deterministic interaction from the shared relative state
$x_{\text{rel}}(0)=(2,1,\pi,1)$.
The human follows the prescribed angular-velocity schedule
$\omega_h=(+2,+2,-2,-2)\,\mathrm{rad/s}$
in successive $0.25\,\mathrm{s}$ segments over a prediction horizon
$T=1\,\mathrm{s}$.
After $T$, the human switches to an adversarial disturbance, and the ego continues with the optimal control derived from the value function.

In Fig.~\ref{fig:one_optimal}, the two computed BRTs sliced at $(\theta,v)=(\pi,1)$ are visualized, where the exteriors of the contours are the computed safe regions. Comparing $\worstbrt$ (green) and $\predbrt(t,\mathcal{X}_{\mathcal F};\textbf{v}_{\text{pred}})$ (yellow), many states considered unsafe under the worst-case scenario are safe in $\predbrt(t,\mathcal{X}_{\mathcal F};\textbf{v}_{\text{pred}})$ based on the predicted human action. However, under the optimal policy computed using the prediction-conditioned BRT, while the ego remains safe during the predicted horizon, the system enters the failure set after the prediction horizon ends and when the human becomes adversarial (at $s\approx 1.46\,\mathrm{s}$) (brown in Fig.~\ref{fig:one_optimal}).

Hence, using $\valueprediction$ for the safety control only ensures safety within the predicted time horizon $T$, whereas using $\valueavoid$ can lead to overly conservative behavior. In the next section, we show an alternative reach-avoid formulation which still leverages the finite-horizon prediction information while providing long-term safety guarantees.

\subsection{Barrier Function-based Safety Filtering}
The avoid value function can be incorporated as a barrier function for safety filtering \cite{choi2021robust}. 
Given a potentially unsafe nominal control input, $\mathbf{u}_\text{nom}$, the following min-norm filter minimally modifies it into a safe action:
\begin{equation} \label{eq:cbf_qp}
\begin{aligned}
    \mathbf{u}^*(s) \ & = \arg\min_{\mathbf{u} \in \mathcal{U}}  \; \| \mathbf{u} - \mathbf{u}_\text{nom}(s) \|^2 \\
    \text{s.t.} \ &  D_s V\big(\mathbf{x}(s), s\big) + \nabla_{\mathbf{x}} V\big(\mathbf{x}(s), s\big)^\top f\big(\mathbf{x}(s), \mathbf{u}, \mathbf{v}\big) \\
    & + \gamma\Big(V\big(\mathbf{x}(s), s\big)\Big) \ge 0, \quad \forall \mathbf{v} \in \mathcal{V},
\end{aligned}
\end{equation}
where $\gamma$ is a class-$\mathcal{K}$ function. For control-affine dynamics, this optimization problem naturally takes the form of a quadratic program. Provided that $V$ is almost-everywhere differentiable, the barrier constraint in \eqref{eq:cbf_qp} is feasible almost everywhere. Leveraging reachability value functions in this manner is prominent in designing barrier functions \cite{wang2026unified}.
\section{Infinite-Horizon Safety from Finite-Horizon Predictions}
\subsection{Prediction-Conditioned Reach-Avoid Value Function}
To guarantee safety over an infinite horizon while utilizing a finite-horizon prediction, 
we consider the following infinite-horizon prediction-conditioned avoid value function
\begin{equation} \label{eq:infty_avoid}
     \valueavoid(x;\ctrlvpred) :=  \min_{\strategypred \in \Xi_{[0,\infty)}}
     \max_{\ctrlu \in \mathcal{U}_{[0,\infty)}} \min_{s \in [0,\infty)} g\big(\mathbf x(s)\big),
\end{equation}
under the time-segmented action model of Player~2 given as 
\begin{equation} \label{eq:hybrid_disturbance}
    \strategypred[u](s) = 
    \begin{cases} 
      \ctrlvpred(s) 
      & \text{for } s \in [0, T), \\
    \xi_v[u](s)
    &\text{for } s \in [T, \infty).
    \end{cases}
\end{equation}
For the initial finite prediction horizon $s \in [0, T]$, Player 2's action is governed by the predicted action $\ctrlvpred(s)$. Beyond this horizon, the prediction is no longer available or reliable, and we must assume Player 2 can behave completely adversarially for the worst-case safety guarantee.

Although \eqref{eq:infty_avoid} spans an infinite horizon, it can be reformulated into a finite-horizon reach-avoid problem on $[0,T]$.
Beyond the prediction horizon ($s \ge T$), the system can evade failure indefinitely under worst-case disturbances if and only if it resides within the infinite-horizon avoid BRT, $\worstbrt$ in \eqref{eq:worstbrt}.
Furthermore, because $\worstbrt$ is control-invariant against all admissible actions of Player 2 (which includes the prediction $\ctrlvpred$), entering $\worstbrt$ at \emph{any} time $s \le T$ is sufficient to guarantee safety for all subsequent time.
Consequently, during the predictable interval $[0, T]$, Player 1's objective simplifies to \textit{avoiding} the failure set $\mathcal{X}_\mathcal{F}$ against $\ctrlvpred$ until it \textit{reaches} the target set $\mathcal{X}_\mathcal{T} := \worstbrt$ within $[0, T]$.
This induces the prediction-conditioned reach-avoid specification captured by the following definition:
\begin{figure}[t]
    \centering
    \includegraphics[width=1.0\linewidth]{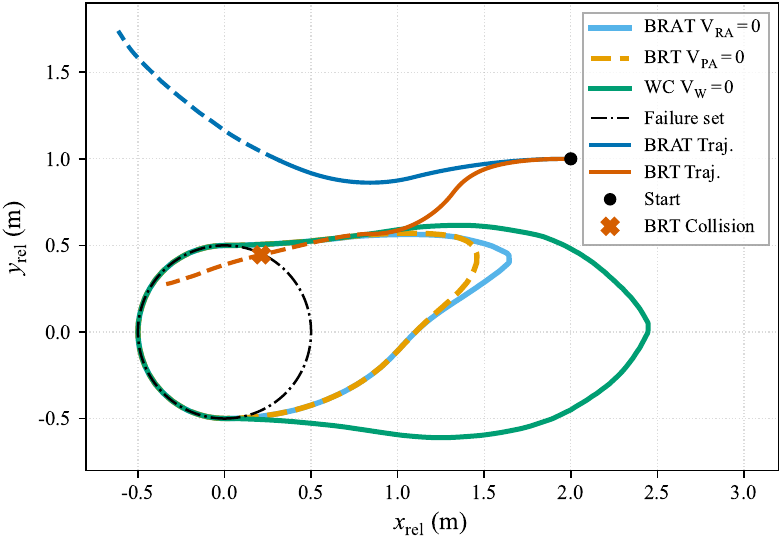}
    \vspace{-1.5em}
    \caption[Optimal trajectories and $V=0$ contours in the initial relative frame.]{%
    Optimal trajectories and $V=0$ contours in the initial relative frame, sliced at $(\theta_{\text{rel}}, v) = (\pi, 1)$ where $\omega_h=(+2,+2,-2,-2)\,\mathrm{rad/s}$. The zero contours depict: infinite-horizon worst-case avoid BRT (green), prediction-conditioned BRAT (light blue), and prediction-conditioned BRT (yellow dashed), and failure set (dash-dotted circle). Trajectories are solid during the prediction horizon ($s < T$) and dashed afterward. After $T = 1\,\mathrm{s}$, the BRT trajectory collides with the failure set (orange cross), whereas the BRAT trajectory safely evades.\hyperref[fn:vid]{\textsuperscript{1}}%
    }
    \label{fig:one_optimal}
    \vspace{-.3em}
\end{figure}
\setcounter{footnote}{1}%
\footnotetext{\phantomsection\label{fn:vid}Videos: \url{https://dainty-cocada-bf4710.netlify.app/}.}

\begin{definition}[Prediction-conditioned BRAT] \label{def: reach-avoid BRT}
The prediction-conditioned backward reach–avoid tube (BRAT) is the set of states from which Player 1 can control the system to reach a target set \( \mathcal{X}_\mathcal{T} \subset \mathbb{R}^{n} \) at some time \( s \in [0, T] \), while avoiding the failure set \( \mathcal{X}_\mathcal{F} \subset \mathbb{R}^{n} \) at all times prior to reaching the target:
\color{black} \begin{equation} \label{eq: ReachAvoid BRT}
\begin{aligned}
& \!\!\!\!\!\!\predbrat(T, \mathcal{X}_\mathcal{F}, \mathcal{X}_\mathcal{T};\ctrlvpred) 
=  \\ &\left\{ x \,\middle|\, 
\begin{array}{l}
\text{under}\; \ctrlv \!=\! \ctrlvpred, \exists \ctrlu \in \mathcal{U}_{[0,T]} \, \exists s \in [0,T], \;\text{s.t.}\; \\
\\ \mathbf x(s) \in \mathcal{X}_\mathcal{T} \ \& \;\; \mathbf x(\tau) \notin \mathcal{X}_\mathcal{F},\ \forall \tau \in [0,s]
\end{array} \!\!\!\!
\right\},
\end{aligned}
\end{equation}
where we set the target set $\mathcal{X}_\mathcal{T} = \worstbrt$. The definition is adopted from \cite{fisac2015reach}.
\end{definition}

Since the failure set $\mathcal{X}_\mathcal{F}$ and target set $\worstbrt$ are captured by $g(x)$ and $\valueworst(x)$ respectively, the prediction-conditioned reach-avoid value function is defined as:
\begin{align} \label{eq:pred_reachavoid}
    & \valuera(x; \ctrlvpred,T) \nonumber\\
    &\;:= \!\!\max_{\ctrlu \in \mathcal{U}_{[0,T]}} \max_{s \in [0,T]} \min \!\left\{ \min_{\tau \in [0,s]} g\big(\mathbf{x}(\tau)\big),\; \valueworst\big(\mathbf{x}(s)\big) \! \right\},
\end{align}
which results in the characterization of the prediction-conditioned BRAT as its zero-superlevel set \cite{fisac2015reach}:
\begin{equation} \label{eq:reachavoid_set}
\predbrat(T,\mathcal{X}_{\mathcal F},\mathcal{X}_{\mathcal T};\ctrlvpred) = \{\, x \mid \valuera(x; \ctrlvpred,T) \ge 0 \,\}.
\end{equation}
Crucially, solving this finite-horizon problem preserves the original infinite-horizon safety value function:

\begin{theorem}
\label{Theorem:reach_avoid_equivalence}
\;\vspace{-2.1em}
\begin{equation}
    \valueavoid(x;\ctrlvpred) = \valuera(x; \ctrlvpred,T).
\end{equation}
Thus, given the infinite-horizon worst-case value function $\valueworst$, the prediction-conditioned avoid value $\valueavoid(x;\ctrlvpred)$ can be computed exactly by solving the finite-time reach-avoid problem. 
For any initial state $x$ with $\valuera(x; \ctrlvpred, T) \ge 0$, there exists an admissible control policy $\mathbf{u}(s) \in \mathcal{U}$ guaranteeing $\mathbf{x}(s) \notin \mathcal{X}_{\mathcal{F}}$ for all $s \in [0, \infty)$, provided the opponent follows $\ctrlvpred(s)$ during $s \in [0, T]$. 
\end{theorem}

\begin{proof}
See Appendix~\ref{proof:reach_avoid_equivalence}.
\end{proof}

\textbf{\textit{Running Example (Continued):}}
We now show the distinction between the prediction-conditioned BRT~\eqref{eq: PredAvoid BRT} and BRAT~\eqref{eq: ReachAvoid BRT}. In addition to the results described in Section~\ref{sec:background}, we present the computed prediction-conditioned BRAT in Fig.~\ref{fig:one_optimal} (blue).
While the finite-horizon avoid policy violates safety shortly after the prediction expires, the reach-avoid policy safely avoids the predicted opponent during $[0, T]$ and remains safe indefinitely thereafter. 
Specifically, the reach-avoid formulation yields a qualitatively different trajectory from the same initial state by actively steering the system to handle post-prediction adversarial behavior. 
This guarantees infinite-horizon safety while remaining substantially less conservative than the worst-case BRT.

\subsection{Safety Filtering via Barrier Functions}
While the reach-avoid formulation provides $V_{RA}$ and the corresponding optimal safety policy, it prioritizes safety and completely ignores performance objectives such as goal-reaching and tracking. 
To balance task efficiency with rigorous safety guarantees, we can employ a continuous-time safety filter in \eqref{eq:cbf_qp} that treats $\valuera$ as a barrier function. 

In practical discrete-time implementations operating with a time step $\Delta t$, evaluating the continuous spatial gradient $\nabla_{\mathbf{x}} \valuera$ can be numerically brittle. 
We therefore formulate the safety filter using a discrete-time barrier function constraint \cite{agrawal2017discrete}. 
Let the approximated discretization (e.g., using Euler integration) be $\mathbf{x}(k+1) = f(\mathbf{x}(k), \mathbf{u}, \ctrlvpred) \Delta t + \mathbf{x}(k)$. 
The discrete-time safety filter is given by: \vspace{-0.25em}
\begin{align} \label{eq:pred_cbf_qp_discrete}
    &\mathbf{u}^*   = \arg\min_{\mathbf{u} \in \mathcal{U}}  \; \| \mathbf{u} - \mathbf{u}_{\text{nom}} \|^2 \quad \text{s.t.} \\
    &\; \resizebox{0.98\linewidth}{!}{$\valuera\big(\mathbf{x}(k\!+\!1); \ctrlvpred, T\!-\!\Delta t\big) \ge (1 - \gamma \Delta t) \valuera\big(\mathbf{x}(k); \ctrlvpred, T\big).$} \nonumber \vspace{-0.25em}
\end{align}
The constraint ensures that the zero-superlevel set of $\valuera$ remains forward invariant across discrete sample steps.

\subsection{Neural Prediction-Conditioned Value Function}
\label{sec:deepreach}
Computing $\valuera$ against all possible predicted action sequences of Player 2 requires solving a high-dimensional HJ Variational Inequality (HJ-VI). 
To overcome the curse of dimensionality, we employ learning-based reachability solvers, specifically DeepReach and its variants \cite{bansal2020deepreach, feng2026gradientfreeneuralhamiltonjacobireachability}, to approximate the HJ-VI solutions.
Since the reach-avoid value function is conditioned on $\ctrlvpred$, we further adapt parameter-conditioned reachability \cite{borquez2022parameter}, where we represent the prediction with a finite parameter vector $\beta = [\ctrlv_1, \ctrlv_2, \dots, \ctrlv_N, \tau]^\top$.
Here, $\{\ctrlv_i\}_{i=1}^N$ denotes the predicted sequence of Player~2's actions over $N$ discrete intervals spanning the prediction horizon $T$, representing $\ctrlvpred$, and $\tau \in [0, \Delta t)$ is a temporal phase offset that aligns the continuous-time system dynamics with the discretely sampled predictions (i.e., accounting for the ``staleness" of the current prediction).
This representation is highly practical since standard trajectory predictors forecast future actions at discrete steps.

The neural value network is then parameterized over the augmented state vector $z = \begin{bmatrix} x , \beta \end{bmatrix}$, 
where $x$ is the relative state of the two players.  
By conditioning on $\beta$, a single model learns to approximate the time-dependent reach-avoid value $\valuera(x; \ctrlvpred, T)$ across varied predictions, enabling real-time safety evaluation without re-solving the HJ-VI at runtime.
Furthermore, this neural implementation enables rapid safety value queries via GPU parallelization, facilitating upcoming extensions to stochastic, multi-agent safety filters. The overall framework is shown in Fig.~\ref{fig:overview}.

\vspace{-0.25em}
\section{Chance-Constrained and Multi-Agent Extension}
While the deterministic formulation provides strict infinite-horizon guarantees against a single adversary, realistic environments introduce predictive uncertainty and multiple neighboring agents.
Due to the high dimensionality and stochasticity, deriving exact, formal safety guarantees under this setting is generally computationally intractable.
Therefore, we here extend the safety filter to \emph{empirically} enhance safety in multi-agent environments with probabilistic trajectory forecasting, without providing formal guarantees.

We first scale the discrete time safety filter~\eqref{eq:pred_cbf_qp_discrete} to an environment populated by $M$ agents, whose collective predicted behaviors represent the uncertain actions of Player 2. Let $j \in \{1, \dots, M\}$ denote the index of each agent. Then, our extended safety filter aims to minimally modify the nominal control input such that it has at least a $1-\epsilon$ probability of barrier constraint satisfaction for each agent:
\begin{align} 
    \mathbf{u}^* \ & = \arg\min_{\mathbf{u} \in \mathcal{U}} \;  \| \mathbf{u} - \mathbf{u}_{\text{nom}} \|^2 \label{eq:multi_agent_dcbf} \\
    \text{s.t.} \ & \mathbb{P} \Big( \valuera\big(\mathbf{x}_{k+1}; \mathbf{v}_{\text{pred}, j}\big) \ge (1 - \gamma \Delta t) \valuera\big(\mathbf{x}_k; \mathbf{v}_{\text{pred}, j}\big) \Big) \nonumber \\
    & \ge 1 - \epsilon, \quad \forall j \in \{1, \dots, M\}. \nonumber
\end{align}

\begin{algorithm}[t]
\caption{Chance-Constrained Multi-Agent Safety Filter}
\label{alg:safety_filter}
\begin{algorithmic}[1]
\Require Current state $\mathbf{x}_k$, nominal control $\mathbf{u}_{\text{nom}}$, predicted particles $\{\mathbf{v}_{\text{pred}, j}^{(i)}\}_{j=1, i=1}^{M, N_p}$
\Ensure Safe control input $\mathbf{u}^*$
\State Sample candidates $\mathbf{u}^{(c)} \in \mathcal{U}_{\text{batch}}$ and compute $\mathbf{x}_{k+1}^{(c)}$
\State Evaluate margins $m_{j,i}^{(c)}$, satisfaction rates $p_{\text{sati}, j}^{(c)}$, and $J^{(c)}$
\If{$\exists c$ such that $\min_j p_{\text{sati}, j}^{(c)} \geq 1- \epsilon$}
    \State $\mathbf{u}^* \gets \arg\min_{\mathbf{u}^{(c)}} J^{(c)}$ 
\ElsIf{$\exists c$ such that $\min_j p_{\text{sati}, j}^{(c)} > 0$} 
    \State $\mathbf{u}^* \gets \arg\min_{\mathbf{u}^{(c)}} \frac{1}{M} \sum_{j=1}^M \max\{1-p_{\text{sati}, j}^{(c)}, \epsilon\}$ 
\Else
    \State $\mathbf{u}^* \gets \arg\max_{\mathbf{u}^{(c)}} \frac{1}{M} \sum_{j=1}^M \min_{i} m_{j,i}^{(c)}$ 
\EndIf

\State \Return $\mathbf{u}^*$ 
\end{algorithmic}
\end{algorithm}

Since the exact evaluation of the constraint satisfaction probability is intractable, we adopt a non-parametric, particle-based approach to approximate this probability by sampling plausible future action sequences.  
Concretely, we sample $N_p$ action sequence candidates (referred to as \textit{particles} from here on) for each neighboring agent from a forecasting distribution, denoted as $\ctrlvpred^{(i)}$ for $i \in \{1, \dots, N_p\}$.
Namely, each particle represents a possible finite-horizon future action for an agent.
Then, the barrier-function constraint satisfaction probability in \eqref{eq:multi_agent_dcbf} can be estimated empirically with the $N$ particle-conditioned reach-avoid values.
The resulting chance-constrained, multi-agent safety filter solves the following nonconvex optimization problem: \vspace{-0.25em}
\begin{equation} \label{eq:chance_constraint}
\resizebox{0.95\linewidth}{!}{%
$\begin{aligned}
    \mathbf{u}^* \ & = \arg\min_{\mathbf{u} \in \mathcal{U}}  \frac{1}{2} \| \mathbf{u} - \mathbf{u}_{\text{nom}} \|^2 \\
    \text{s.t.} \ & \frac{1}{N_p} \sum_{i=1}^{N_p} \mathbbm{1} \Big( \valuera\big(\mathbf{x}_{k+1}; \mathbf{v}_{\text{pred}, j}^{(i)}\big) \ge (1 - \gamma \Delta t) \valuera\big(\mathbf{x}_k; \mathbf{v}_{\text{pred}, j}^{(i)}\big) \Big) \\
    & \ge 1 - \epsilon, \quad \forall j \in \{1, \dots, M\}.
\end{aligned}$} \vspace{-0.25em}
\end{equation}

To solve \eqref{eq:chance_constraint} in real time, we deploy a GPU-parallelized sampling-based solver (Algorithm~\ref{alg:safety_filter}), which iteratively estimates the optimal solution $\mathbf{u}^*$ with a batch of control candidates $\mathbf{u}^{(c)} \in \mathcal{U}_{\text{batch}}$. 
For each candidate $c$, we evaluate the discrete-time safety constraint margins against each particle $i$ from each agent $j$, denoted as $m_{j,i}^{(c)} := \valuera\big(\mathbf{x}_{k+1}; \mathbf{v}_{\text{pred}, j}^{(i)}\big) - (1 - \gamma \Delta t) \valuera\big(\mathbf{x}_k; \mathbf{v}_{\text{pred}, j}^{(i)}\big)$. 
The empirical satisfaction probability of the $c^\text{th}$ candidate on the $j^\text{th}$ agent is then $p_{\text{sati}, j}^{(c)} := \frac{1}{N} \sum_{i=1}^N \mathbbm{1}(m_{j,i}^{(c)} \geq 0)$, and the nominal tracking cost is $J^{(c)} :=  \| \mathbf{u}^{(c)} - \mathbf{u}_{\text{nom}} \|^2$. 

The solver evaluates these metrics hierarchically. When strictly feasible solutions exist (i.e., all $M$ probability constraints are empirically satisfied: $\min_j p_{\text{sati}, j}^{(c)} \geq 1- \epsilon$), the filter selects the candidate minimizing $J^{(c)}$. If \eqref{eq:chance_constraint} is infeasible, the filter falls back to minimizing the average excess violation probability. Finally, if all candidates yield a 100\% violation probability for at least one agent, it maximizes the average worst-case safety margins to mitigate collisions.

\section{SIMULATION}
We evaluate the proposed safety filter in social navigation simulations, where the ego robot navigates to a goal while avoiding pedestrians, with the same ego and human dynamics as in the running example in Sec.~\ref{sec:background}.
We first consider a single human whose finite-horizon future actions are known exactly (Sec.~\ref{sec:sim_single}), and then multiple humans with probabilistic action predictions (Sec.~\ref{sec:sim_multi}). 

\emph{\textbf{Baseline Methods.}}
We compare three types of HJ value functions:
\textbf{BRAT (proposed)} uses $\valuera$~\eqref{eq:pred_reachavoid}, which avoids failure against $\ctrlvpred$ and reaches $\worstbrt$ within $T$;
\textbf{BRT} uses $\valueprediction$~\eqref{eq:predavoid_value} with $t=T$, which avoids failure against $\ctrlvpred$ over $[0,T]$ but imposes no requirement beyond $T$;
and \textbf{WC-BRT} uses the infinite-horizon worst-case value $\valueworst$, which ignores the prediction.
Unless stated otherwise, each value function serves as the barrier in the discrete-time safety filter.

In the multi-human case, we additionally compare against two planners that use the predictions directly:
\textbf{CC-MPC}, which optimizes an action sequence over the horizon $T$ using a weighted sum of a goal-reaching cost and effort costs, subject to collision chance constraints against the predicted human trajectories~\cite{ren2024recursively, sung2026prfmpc, nair2024predictive};
and \textbf{WC-CC-MPC}, which further imposes the terminal constraint $\valueworst(\mathbf{x}(T)) \ge 0$, i.e., $\mathbf{x}(T) \in \worstbrt$, in the CC-MPC. 
We solve these MPC problems with an MPPI-based solver~\cite{williams2017model}, using 2 sampling iterations with  $|\mathcal{U}_{\text{batch}}|{=}64$ control sequence candidates each.
The maximum violation rate $\epsilon$ is set to $0.05$, and the one with the lowest violation rate is applied if no sampled sequence satisfies the safety constraints.

\subsection{Single Human with Deterministic Motion} \label{sec:sim_single}
We here evaluate the baselines against a single human whose finite-horizon future actions are known exactly. This is the setting of the running example, in which the infinite-horizon safety guarantee of BRAT is established. 
The value functions conditioned on a fixed predicted action sequence are numerically solved using OptimizedDP~\cite{Bui2026OptimizedDP}, a grid-based HJ solver.
As in~\eqref{eq:hybrid_disturbance}, the human executes the predicted sequence $\ctrlvpred = [2, 2, -2, -2]^\top$ rad/s over the prediction horizon $s \in [0, T]$ ($T = 1.0$ s, $\Delta t = 0.25$ s), after which it acts adversarially.
We sample 1000 random initial states at which $\valuera(x) \in [0.05, 1.0]$, and in each trial, the robot executes the corresponding optimal safety control of each value function without filtering.

The optimal policy of BRT yields a collision rate of 7.9\%, whereas that of BRAT reduces it to 2.0\%.
In 6.1\% of the trials, the robot collides under BRT but remains safe under BRAT.
This confirms that the terminal reachability constraint prevents myopic actions that become irrecoverable once the prediction horizon ends.
The remaining collisions under BRAT are attributed to numerical errors in the grid-based value function computation.
We further evaluate the conservatism by comparing the volumes of the unsafe sets in Fig.~\ref{fig:one_optimal}.
BRAT is only marginally more conservative than BRT, with an unsafe set 1.43\% larger than that of BRT, whereas the unsafe set of WC-BRT is 66.2\% larger.

\begin{figure}[t]
    \centering
    \includegraphics[width=1.0\linewidth]{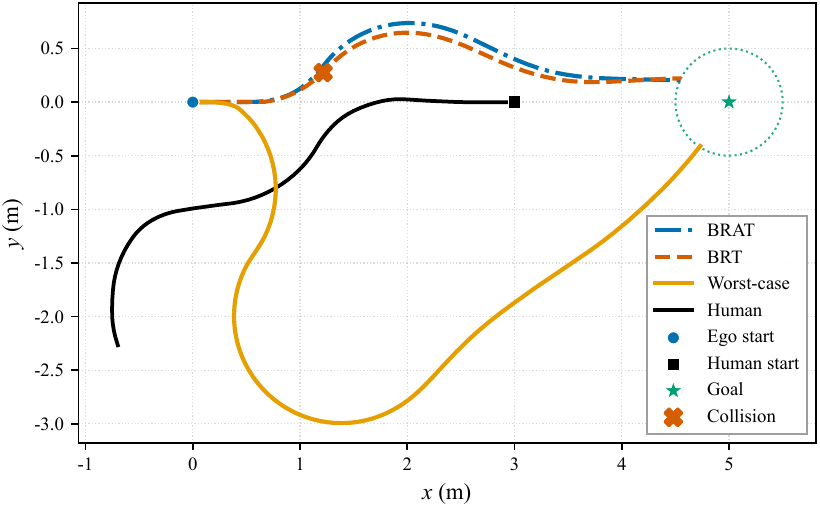}
    \vspace{-1.2em}    
    \caption{Closed-loop trajectories under identical initial states and the same human realization. WC-BRT is overly conservative, BRT collides, and BRAT reaches the goal safely. \protect\textsuperscript{\ref{fn:vid}}}
    \label{fig:running_example}
    \vspace{-.3em}
\end{figure}
We then use each value function to filter a nominal goal-reaching controller via~\eqref{eq:pred_cbf_qp_discrete}, and Fig.~\ref{fig:running_example} shows the resulting closed-loop trajectories.
With BRAT, the robot avoids the human and reaches the goal without excessive conservatism.
In contrast, the BRT-based filter collides with the human, and the WC-BRT-based filter remains safe but moves overly conservatively, as it guards against arbitrary human actions.

\subsection{Multiple Humans with Probabilistic Motion} \label{sec:sim_multi}
We next evaluate the chance-constrained multi-agent safety filter (Algorithm~\ref{alg:safety_filter}), where the robot navigates among multiple humans with stochastic motion to a goal that is 10~m away from the initial position.
We employ learning-based reachability solver~\cite{feng2026gradientfreeneuralhamiltonjacobireachability} to obtain the learned prediction-conditioned value function as explained in Sec.~\ref{sec:deepreach}.

\textit{\textbf{Human motion model.}}
Each human moves at a constant speed $v_h = 1$ m/s with a varying angular velocity~$\omega$, which is updated every $\Delta t = 0.25$~s according to a latent intent and phase $(I,\phi)$ that the robot cannot observe directly.
We adopt five intents $I\in\{1,\ldots,5\}$, capturing straight, turning, and straight-then-turn motions.
Each intent corresponds to a four-step primitive spanning the prediction horizon $T=1$~s, with phase $\phi\in\{0,1,2,3\}$ and mean angular velocity sequence $(\mu_{I,0},\mu_{I,1},\mu_{I,2},\mu_{I,3})$:
\begin{equation}
\begin{aligned}
I{=}1&:\; (0,\,0,\,0,\,0)
&&\text{(go straight)},\\
I{=}2&:\; (1,\,1,\,1,\,1)
&&\text{(left turn)},\\
I{=}3&:\; (0,\,0.1,\,1,\,1)
&&\text{(straight then left)},\\
I{=}4&:\; (-1,\,-1,\,-1,\,-1)
&&\text{(right turn)},\\
I{=}5&:\; (0,\,-0.1,\,-1,\,-1)
&&\text{(straight then right)}.
\end{aligned}
\end{equation}
At phase $\phi$, the executed angular velocity is sampled from a Gaussian distribution as $\omega \sim \mathcal{N}(\mu_{I,\phi},\,\sigma_{\phi}^{2})$, with noise levels $\sigma=(0.1,0.2,0.3,0.4)$ that grow with the phase.
After each step, the human retains its intent and advances to the next phase with a probability $p_{\mathrm{stay}}=0.8$. Otherwise, it switches to a different, uniformly sampled intent and restarts at $\phi=0$.

\emph{\textbf{Particle generation.}}
At each time step, the robot receives $N_p{=}100$ particles per human, each being a sampled angular velocity sequence over the horizon $T$. We consider two sources of particles:
\textbf{True belief:} particles are rolled out from the ground-truth motion model above, starting from the human's true $(I,\phi)$ and fully capturing the intent switching behavior.
\textbf{Predicted belief:} a Bayesian filter updates a belief over $(I,\phi)$ (i.e., maintaining a 20D belief vector) online from the observed $\omega$, and particles are rolled out from latent states sampled from this belief.

Since the ground-truth value of $\valueworst$ jointly against many humans can be intractable to compute and overly conservative, WC-BRT uses a least-restrictive filter based on pairwise $\worstbrt$.
Specifically, the robot applies the nominal control unless it is near the boundary of the pairwise $\worstbrt$ of any human, in which case it applies the optimal control of the most critical pair.

For each number of humans (1, 5, and 10), we run 1000 Monte Carlo trials where collision occurs without safety constraints and report the following metrics.
\textbf{Collision rate (Coll., \%):} percentage of trials in which the robot collides with any human within a collision radius of 0.5~m. 
\textbf{Timeout rate (TO, \%):} percentage of collision-free trials in which the robot does not reach the goal within the time limit of 20~s. 
\textbf{Time to reach (TR, s):} time taken to reach within 0.5 m of the goal, averaged over trials that do not involve collisions or timeouts.
\textbf{Computation time (Comp., ms):} average time per step for safety filtering (BRAT, BRT, WC-BRT) or planning (CC-MPC, WC-CC-MPC), measured on an NVIDIA GeForce RTX 4090 GPU and an AMD EPYC 9554 CPU.
The results are summarized in Table~\ref{tab:simulation_results}.

\begin{table*}[t]
\centering
\caption{Simulation Results: Collision Rate (Coll., \%), Timeout Rate (TO, \%), Time-to-Reach (TR, $\mathrm{s}$), and Computation Time (Comp., $\mathrm{ms}$)}
\label{tab:simulation_results}
\vspace{-0.8em}
\footnotesize
\setlength{\tabcolsep}{4pt}
\begin{tabular}{|l|c||c|c|c|c||c|c|c|c||c|c|c|c|}
\hline
\multirow{2}{*}{\textbf{Method}} & \multirow{2}{*}{\textbf{Belief}} & \multicolumn{4}{c||}{\textbf{1 Human}} & \multicolumn{4}{c||}{\textbf{5 Humans}} & \multicolumn{4}{c|}{\textbf{10 Humans}} \\
\cline{3-14}
& & Coll. & TO & TR & Comp. & Coll. & TO & TR & Comp. & Coll. & TO & TR & Comp. \\
\hline
\hline
\multirow{2}{*}{\textbf{BRAT (Proposed)}} & True & 0.1 & 1.00 & 9.84 & 7.4 & 1.0 & 2.53 & 10.32 & 20.1 & 3.8 & 5.51 & 10.90 & 34.3 \\
\cline{2-14}
& Pred. & 0.2 & 1.10 & 9.89 & 8.0 & 1.5 & 2.44 & 10.42 & 19.9 & 5.4 & 5.81 & 10.96 & 33.7 \\
\hline
\multirow{2}{*}{\textbf{BRT}} & True & 0.7 & 0.30 & 9.93 & 7.5 & 1.4 & 1.52 & 10.39 & 20.7 & 4.6 & 3.56 & 11.04 & 33.1 \\
\cline{2-14}
& Pred. & 0.4 & 0.40 & 9.95 & 7.2 & 3.0 & 1.75 & 10.47 & 19.9 & 5.5 & 5.50 & 11.20 & 32.8 \\
\hline
\multirow{2}{*}{\textbf{CC-MPC}} & True & 5.5 & 0.85 & 9.70 & 16.4 & 11.5 & 1.58 & 9.87 & 16.6 & 19.3 & 3.47 & 10.11 & 21.8 \\
\cline{2-14}
& Pred. & 6.8 & 0.21 & 9.73 & 16.3 & 15.3 & 1.42 & 9.94 & 17.0 & 22.2 & 4.24 & 10.26 & 21.3 \\
\hline
\multirow{2}{*}{\textbf{WC-CC-MPC}} & True & 1.8 & 3.36 & 10.19 & 19.3 & 7.5 & 6.27 & 10.86 & 19.1 & 15.3 & 15.35 & 11.60 & 21.4 \\
\cline{2-14}
& Pred. & 3.2 & 2.58 & 10.20 & 19.4 & 10.6 & 5.59 & 10.92 & 19.6 & 20.0 & 13.50 & 11.75 & 21.9 \\
\hline
\textbf{WC-BRT} & - & 0.2 & 3.41 & 10.35 & 0.63 & 3.8 & 9.36 & 10.88 & 1.25 & 11.3 & 16.46 & 11.65 & 1.80 \\
\hline
\end{tabular}
\end{table*}

The results show a trade-off between safety and progress as the crowd becomes denser.
CC-MPC keeps the lowest timeout rate, but its collision rate grows rapidly with the number of humans.
Adding the worst-case terminal constraint only marginally reduces collisions while increasing timeouts significantly.
This indicates that finite-horizon chance constraints alone cannot ensure safety beyond the planning horizon, or even within the planning horizon.

The HJ-based filters are substantially safer, and BRAT achieves the lowest collision rate in every setting.
With 5 humans, BRAT collides in 1.0\% and 1.5\% of trials (true and predicted beliefs), compared with 1.4\% and 3.0\% for BRT and 3.8\% for WC-BRT.
With 10 humans, BRAT collides in 3.8\% and 5.4\% of the trials, compared with 4.6\% and 5.5\% for BRT and 11.3\% for WC-BRT.
This comes at a higher timeout rate than BRT, since BRAT keeps a valid fallback beyond the prediction horizon.
Still, BRAT times out less often than WC-BRT (16.46\%) while being safer.
Notably, BRAT reaches the goal faster than BRT on average, indicating that BRAT proactively considers long-term safety, thereby generating more efficient global trajectories, whereas BRT acts myopically.
Finally, BRAT's performance changes marginally between true and predicted beliefs, and its computation time stays comparable to CC-MPC.

\begin{figure*}[!ht]
    \centering
    \captionsetup[subfloat]{labelformat=empty}{{\includegraphics[width=1.0\textwidth]{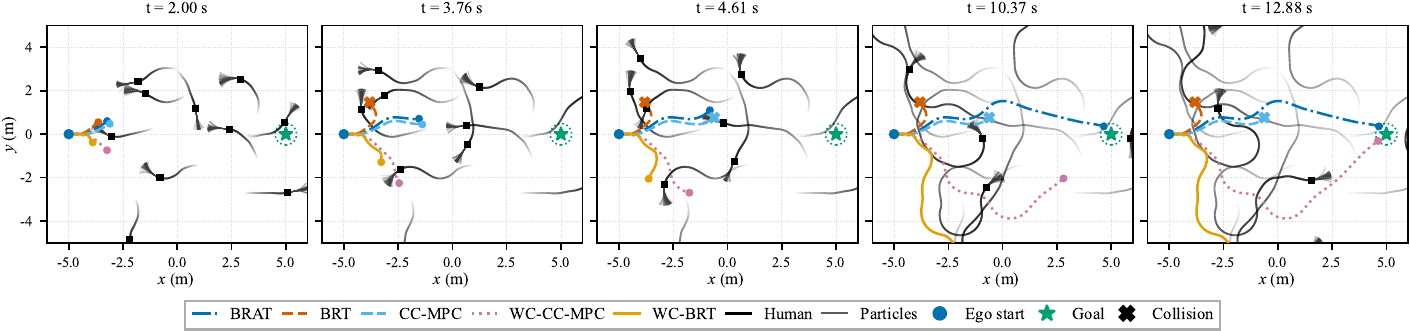} }}
    \vspace{-12pt} 
    \caption{Snapshots of a representative trial with 10 humans. Black squares and lines show the humans and their past trajectories, and gray lines show the predicted particles. BRT and CC-MPC collide (crosses), WC-BRT and WC-CC-MPC detour widely, and BRAT reaches the goal safely and earliest. \protect\textsuperscript{\ref{fn:vid}}}
    \label{fig:BRAT_snapshot}
    \vspace{-1.2em}
\end{figure*}

Fig.~\ref{fig:BRAT_snapshot} shows a representative trial with 10 humans, where all methods start from the same initial state and face the same human motions.
BRAT safely reaches the goal at $t\!=\!10.37$~s while WC-BRT and WC-CC-MPC are still detouring, and BRT and CC-MPC collide early.

\section{CONCLUSIONS}
This paper presents a prediction-conditioned reach-avoid formulation that bridges finite-horizon trajectory prediction and infinite-horizon safety. By requiring the robot to reach a worst-case safe set before the prediction horizon ends, the framework leverages forecasts to mitigate conservatism without committing to states that may become unavoidable hazards once predictions expire. We use this value function as a barrier within a safety filter and extend it to multi-agent settings with uncertain predictions via a chance-constrained filtering scheme. In simulation, our method consistently achieves the lowest collision rate among all baselines while remaining efficient.

Despite these promising results, several limitations remain. First, our formal infinite-horizon guarantees hold only for a single dynamic agent under exact, deterministic predictions. Second, the particle-based chance-constrained filter remains computationally intensive, and the learned value function currently ignores static obstacles in the environment. Future work will focus on incorporating static obstacle constraints, optimizing computational efficiency for real-time onboard deployment, and validating the framework through hardware experiments in real-world human-robot interaction.








\bibliographystyle{IEEEtran}
\bibliography{reference}

\appendix
\subsection{\textit{Proof} of Theorem~\ref{Theorem:reach_avoid_equivalence}.}
\label{proof:reach_avoid_equivalence}


From \eqref{eq:infty_avoid}, by breaking down $\strategypred$ with \eqref{eq:hybrid_disturbance}, we have
\begin{align} \label{eq:va_vw} 
    \valueavoid(x; & \ctrlvpred) = \max_{\ctrlu  \in \mathcal{U}_{[0,T]}} \min \Bigg\{ \min_{s\in[0,T]} g(\mathbf{x}(s)) \Big|_{\ctrlv = \ctrlvpred}, \nonumber \\
    &\qquad\qquad\qquad\;\;\; \min_{\xi_v \in \Xi_{[T,\infty)}} \max_{\ctrlu \in \mathcal{U}_{[T,\infty)}}\min_{s\in[T,\infty)} g(\mathbf{x}(s))\Bigg\} \nonumber\\
    &= \max_{\ctrlu \in \mathcal{U}_{[0,T]}} \min \Big\{ \min_{s\in[0,T]} g(\mathbf{x}(s)),\, \valueworst(\mathbf{x}(T)) \Big\}.
\end{align}
We now show \eqref{eq:va_vw} equals $\valuera$ in \eqref{eq:pred_reachavoid}.

\noindent Part A ($\valuera \ge \valueavoid$):
\begin{align*}
    \valuera
    &= \max_{\ctrlu \in \mathcal{U}_{[0,T]}} \max_{s \in [0,T]} \min \Big\{ \min_{\tau \in [0,s]} g(\mathbf{x}(\tau)),\, \valueworst(\mathbf{x}(s)) \Big\} \\
    &\overset{s=T}{\ge} \max_{\ctrlu \in \mathcal{U}_{[0,T]}} \min \Big\{ \min_{\tau \in [0,T]} g(\mathbf{x}(\tau)),\, \valueworst(\mathbf{x}(T)) \Big\}
    = \valueavoid.
\end{align*}

\noindent Part B ($\valueavoid \ge \valuera$): Let $(\mathbf{u}_{\text{RA}}^*, s^*)$ attain the maximum in \eqref{eq:pred_reachavoid}, and define the stitched control policy $\hat{\ctrlu}(\tau) = \mathbf{u}_{\text{RA}}^*(\tau)$ for $\tau \in [0, s^*]$ and $\hat{\ctrlu}(\tau) = \mathbf{u}_W^*(\tau)$ for $\tau \in (s^*, T]$. Here, $\mathbf{u}_W^*$ denotes the optimal recovery policy. Then,
\begin{align*}
\valueavoid(x; & \ctrlvpred) = \max_{\ctrlu\in\mathcal{U}_{[0,T]}} \min \left\{ \min_{s\in[0,T]} g(\mathbf{x}(s)), \valueworst(\mathbf{x}(T)) \right\} \\
&\geq \min  \left\{ \min_{\tau\in[0,T]} g(\mathbf{x}(\tau; \hat{\ctrlu})), \valueworst(\mathbf{x}(T; \hat{\ctrlu})) \right\} \\
&=\min \Big\{ \min_{\tau\in[0,s^*]} g(\mathbf{x}(\tau; \mathbf{u}_{\text{RA}}^*)) , \\
& \min_{\tau\in(s^*,T]} g(\mathbf{x}(\tau; \mathbf{x}(s^*), \mathbf{u}_W^*)) , \valueworst(\mathbf{x}(T; \mathbf{x}(s^*), \mathbf{u}_W^*)) \Big\}.
\end{align*}
By the definition of $\valueworst(\mathbf{x}(s^*))$, applying $\mathbf{u}_W^*$ on $(s^*, T]$ against the admissible disturbance $\ctrlvpred$ (not necessarily worst-case) guarantees $g(\mathbf{x}(\tau)) \ge \valueworst(\mathbf{x}(s^*))$ for all $\tau \in (s^*, T]$ and $\valueworst(\mathbf{x}(T)) \ge \valueworst(\mathbf{x}(s^*))$. From this, we get:
\begin{align*}
\valueavoid &\ge \min \left\{ \min_{\tau\in[0,s^*]} g(\mathbf{x}(\tau; \mathbf{u}_{\text{RA}}^*)), \valueworst(\mathbf{x}(s^*; \mathbf{u}_{\text{RA}}^*)) \right\} = \valuera.
\end{align*}
Since $\valuera \!\ge\!\valueavoid$ and $\valueavoid \!\ge \!\valuera$, we conclude $\valueavoid \!= \!\valuera$. \hfill $\Box$

\end{document}